# PointLink: Where Should Height Enter a BEV Detector?

Haichuan Li
haichuan.li@evenrobot.com
https://haichuan.evenrobot.com/blog/pointlink/

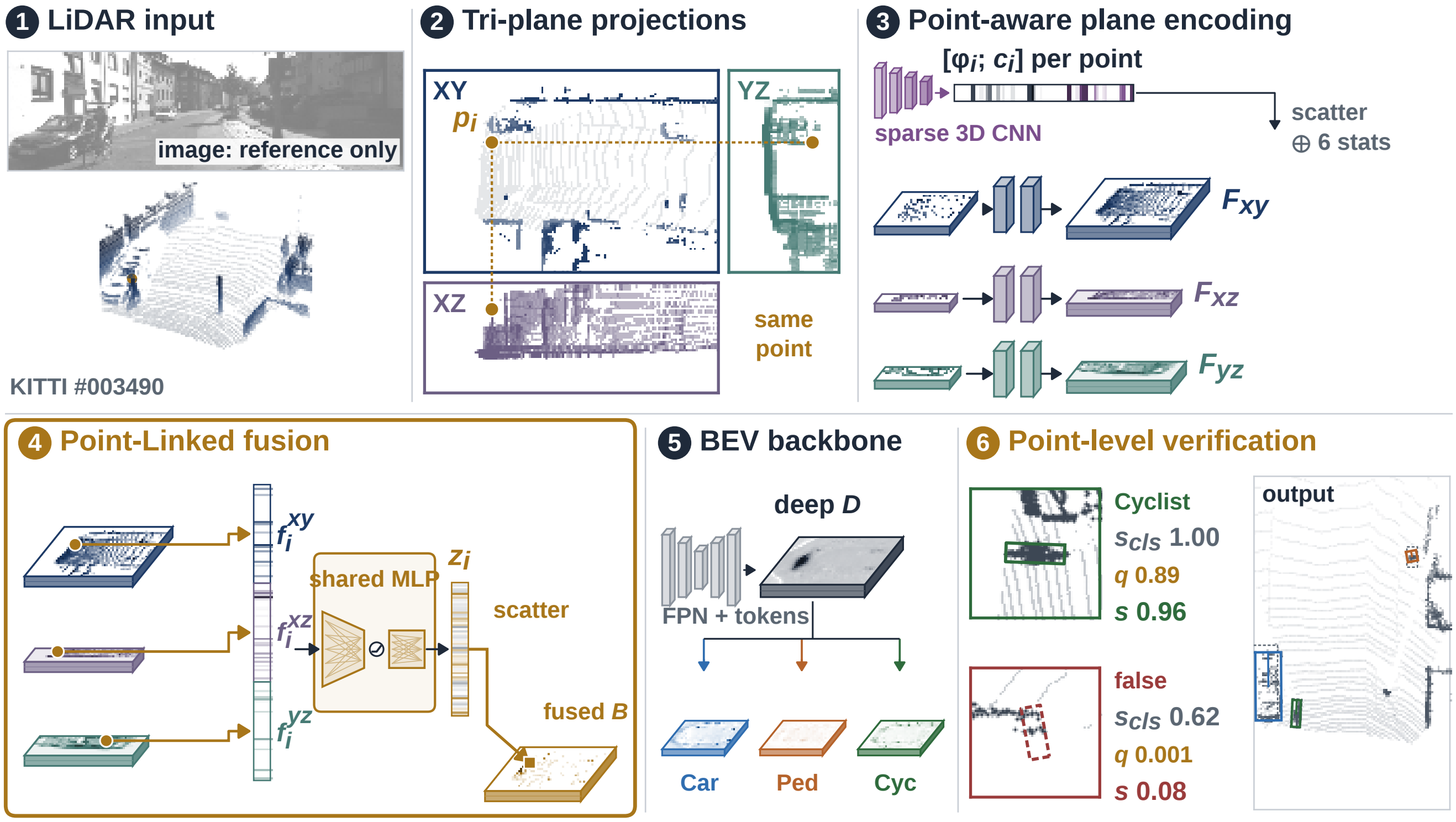

Figure 1. **Point-Linked.** A LiDAR sweep is projected onto XY/XZ/YZ planes, each encoded by a lightweight 2D encoder. Point-Linked fusion gathers the three plane features of the *same* point $p_i$, fuses them with a shared MLP and scatters the result to the XY-BEV map. A shared BEV backbone with class-conditioned plane routing feeds class-specific heads; only Car receives a center-only refinement.

## Abstract

*Bird's-eye-view (BEV) LiDAR detectors are efficient, but they collapse the height axis that separates thin, articulated objects such as pedestrians and cyclists from clutter with a similar footprint. We present a detector that injects height through the points themselves: per-cell height statistics, a height-aware descriptor for every point, a sparse 3D branch at 5 cm horizontal resolution, and side and front projections of the scan are all linked through the points they share, and the fused point tokens are scattered back onto the BEV grid before detection. A point-level verifier then refines every candidate box and re-scores it by its predicted IoU. On the official KITTI test leaderboard, the detector sets the state of the art in moderate BEV AP among LiDAR-only methods for pedestrians (52.77%) and cyclists (74.59%), surpassing camera–LiDAR fusion methods as well, and achieves the best hard BEV AP for cars (87.67%). On the official JRDB leaderboards, the same architecture ranks first on all official metrics of JRDB 2022 and on all AP metrics of JRDB 2019, improving 3D $AP_{0.5}$ by more than 10 points on both and $AP_{0.7}$ by 75% and 58% relative to the previous best. KITTI is captured by a 64-beam LiDAR on a car driving through road scenes, JRDB by two 16-beam LiDARs on a mobile robot navigating mainly indoor environments; leading both official leaderboards demonstrates that the design generalises across sensors, platforms and scenes. We further trace the remaining car error to the length ambigu-*

*ity of distant, partially observed cars.*

# 1. Introduction

LiDAR-based 3D object detection is a core component of autonomous vehicles and of mobile robots that operate among people. Most efficient detectors process the point cloud in a bird's-eye view (BEV): points are scattered into a ground-plane grid and 2D convolutions predict oriented boxes [15, 36]. A car's footprint alone is distinctive; a pedestrian's is not. A pedestrian covers only a few BEV cells, and its footprint is nearly indistinguishable from that of a pole, a sign or a tree trunk; what tells them apart is the vertical structure that the projection onto the ground plane discards.

Two families of remedies exist. One adds further projections of the scan—range or front views, or side planes—and fuses them with the BEV [11, 42]. The other processes the points in 3D, with voxel or point backbones [4, 27, 35]. Both are evaluated as complete systems, which leaves a basic design question open: *where* should vertical information enter a BEV detector, and which of these sources matters once the others are present?

We answer this question with PointLink, a detector that keeps every source available and lets each be removed in a controlled way. Each BEV cell carries height statistics of its points; every point carries a descriptor of its height relative to its cell; a lightweight sparse 3D branch at 5 cm horizontal resolution encodes local 3D shape; and two vertical planes provide side and front views. All sources are linked through the points: each point gathers the features of the cells it projects to, and the fused point tokens are scattered back onto the BEV grid. A point-level verifier then refines every candidate box and re-scores it from the raw points it contains.

Controlled ablations with three seeds per configuration show how the sources interact. Point-level 3D context carries the largest single gain: the sparse 3D branch adds 4.8 moderate BEV AP for pedestrians on KITTI, and the point-level verifier adds 2.0 for cars and 1.9 for pedestrians. The vertical planes and the point-level 3D context carry overlapping height information; linked through the points before the BEV is formed, they jointly provide the vertical evidence that thin objects require.

**State of the art on the official KITTI test leaderboard.** On the official KITTI test server, our detector sets the state of the art in moderate BEV AP among LiDAR-only methods for pedestrians (52.77, $+2.20$ over the previous best) and cyclists (74.59, $+1.98$), and surpasses camera–LiDAR fusion methods on both classes as well. It also leads on hard pedestrians (50.25, $+3.27$) and hard cyclists (68.04, $+2.22$), and achieves the best hard BEV AP for cars (87.67).

**State of the art on the official JRDB leaderboards.** On the official JRDB 3D detection leaderboards, the same architecture ranks first on all four official metrics of JRDB 2022 and on all three AP metrics of JRDB 2019. The margin is largest at strict overlap: 3D AP at IoU 0.5 rises from 48.53 to 58.98 on JRDB 2022 and from 48.07 to 58.37 on JRDB 2019, and AP at IoU 0.7 rises from 7.46 to 13.07 ($+75\%$) and from 7.13 to 11.24 ($+58\%$).

**One design, two very different worlds.** The two benchmarks share almost nothing beyond the task. KITTI is recorded by a 64-beam LiDAR mounted on a car driving through urban and rural roads; JRDB is recorded by two 16-beam LiDARs on a mobile robot navigating mainly indoor scenes, where people stand close together, occlude one another and appear at short range from a low viewpoint. Leading both official leaderboards with the same design shows that injecting height through the points generalises across sensors, platforms and scenes.

**The source of the remaining car error.** We locate the remaining car error precisely (Sec. 4.6). An oracle decomposition shows that the backbone recalls almost all moderate cars; the remaining loss lies in localisation and ranking, concentrated on cars beyond 30 m and along their length—the direction in which a scan of one or two visible faces leaves the extent ambiguous. The error persists under test-time augmentation, ensembling, neighbourhood box voting, a finer BEV grid, range-simulation augmentation and a learned point-profile refiner, which places its source in the observation rather than in the model. We further show that frame-level cross-validation on KITTI overstates the benefit of learned refiners severalfold, because frames of the same drive leak across folds.

In summary, our contributions are:

- **SOTA on the official KITTI leaderboard.** Best LiDAR-only moderate BEV AP for pedestrians (52.77) and cyclists (74.59), ahead of camera–LiDAR fusion methods as well, and the best hard BEV AP for cars (87.67).
- **SOTA on the official JRDB leaderboards.** First place on all official metrics of JRDB 2022 and on all AP metrics of JRDB 2019, with more than 10 points higher 3D AP at IoU 0.5 on both. Together with KITTI, this establishes a single design that leads in outdoor driving and in crowded indoor–outdoor robot navigation.
- **Where height enters a BEV detector.** A controlled study over all vertical sources shows that point-level 3D context, linked into the BEV through the points before the grid is formed, carries the largest gain, and that it shares its height information with the vertical-plane projections.
- **The source of the remaining car error.** We trace it to the length ambiguity of distant, partially observed cars, and identify scene leakage across frame-level folds as a pitfall that overstates learned refiners on KITTI.

## 2. Related Work

**BEV and voxel detectors.** Most efficient LiDAR detectors predict boxes on a ground-plane grid. VoxelNet [41] and SECOND [35] encode voxels with sparse 3D convolutions before collapsing the height axis, PointPillars [15] summarises each BEV column with a small point network, and SCNet [31] subdivides the columns into coded sub-voxels. CenterPoint [36] predicts objects as heatmap peaks. CIA-SSD [39] aligns classification confidence with localisation quality, and SE-SSD [40] adds a self-ensembling teacher, an orientation-aware distance-IoU loss and shape-aware augmentation.

**Point-based and point–voxel detectors.** Point-based detectors keep fine 3D structure: PointRCNN [25] generates proposals directly from points, Point-GNN [28] reasons over a graph of points, and SASA [3] makes set abstraction semantics-aware. Part-$A^2$ [26], PV-RCNN [27] and its self-attention variant DSA-PV-RCNN [1] combine a voxel backbone with point-level keypoints, and Voxel R-CNN [4] and CasA [32] refine proposals from pooled voxel features. BtcDet [34] and SPG [33] recover the shape of occluded or sparsely scanned objects.

**Multi-view projections.** A further line of work projects the scan onto additional views and fuses them with the BEV: the perspective or range view in MVF [42], RangeDet [5] and RangeIoUDet [18], or several orthogonal planes in TPVFormer [11]; factorised plane representations are also widely used for neural fields and 3D generation [2, 6]. These methods report the benefit of the additional views for a complete system.

**Sensor fusion.** Fusion methods bring image evidence to the sparse returns of small objects. F-PointNet [24] and F-ConvNet [30] search frustums cut by 2D detections, and Faraway-Frustum [38] applies this to distant, sparsely scanned objects. AVOD-FPN [13] fuses image and BEV features in a shared region-proposal network, VMVS [14] synthesises virtual views around pedestrian proposals, PointPainting [22] decorates points with semantic segmentation scores, 3D-CVF [37] fuses camera and LiDAR features in a common voxel space, and EPNet [10] and EPNet++ [20] enhance point features with image semantics. Camera-only BEV detectors such as BEVDepth [17] have also been evaluated for person detection [29].

**People detection for mobile robots.** JRDB [23] provides 360° LiDAR scans recorded by a social robot, predominantly indoors, in crowded university buildings, and has driven methods for 3D pedestrian detection from robot viewpoints: Person-MinkUNet applies sparse 3D convolutions, TANet [19] and TANet++ [21] use triple attention against noisy points, PiFeNet [16] uses attentive pillars for real-time detection, RPEA [8] uses residual paths with efficient attention, and DCCLA [9] uses dense cross connections with linear attention.

## 3. PointLink

Figure 1 gives an overview. A LiDAR scan is described on three orthogonal planes—the ground plane and two vertical planes—each encoded by its own 2D CNN (Sec. 3.1); a sparse 3D context branch enriches the point features that feed all three planes (Sec. 3.2). Every point then links the three plane cells it projects to, and the fused point tokens are scattered back onto the BEV grid, together with class-specific routes from the vertical planes (Sec. 3.3). A BEV backbone and dense heads predict boxes (Sec. 3.4), and a point-level verifier refines and rescores the candidates from their raw points (Sec. 3.5).

### 3.1. Tri-plane representation

Let a scan contain points $p_i = (x_i, y_i, z_i, r_i)$ in the sensor frame, with $x$ forward, $y$ left and $z$ up. We discretise three planes over the detection range: the ground plane $xy$ with $H \times W$ cells and the two vertical planes $xz$ ($Z \times W$) and $yz$ ($Z \times H$), which share the BEV discretisation along $x$ and $y$ and add $Z$ cells in height. Each point projects to one cell per plane, with indices $\pi_{xy}(i)$, $\pi_{xz}(i)$ and $\pi_{yz}(i)$.

Each plane cell is described by statistics of its points along the axis the plane drops—height for the ground plane, depth and lateral position for the vertical planes—together with learned point embeddings. A shared MLP maps a height-aware descriptor of every point, which encodes its position relative to its BEV cell, to an embedding $e_i$ that is max-pooled into the cells of every plane. Three plane encoders, one per plane and without weight sharing, turn these inputs into feature maps $\mathbf{F}_{xy}$, $\mathbf{F}_{xz}$ and $\mathbf{F}_{yz}$.

The vertical planes see each object from the side and from the front. Unlike the ground plane, which collapses a pedestrian onto a few cells, they keep the vertical extent and shape of thin objects: a person, a pole and a cyclist have similar footprints but distinct profiles in $\mathbf{F}_{xz}$ and $\mathbf{F}_{yz}$ (Fig. 1). All three planes are 2D grids, so the vertical structure is encoded at the cost of 2D convolutions.

### 3.2. Sparse 3D context

The plane statistics summarise each cell, but local 3D shape spans neighbouring cells in all three directions. We add a lightweight sparse 3D branch: a multi-scale sparse convolutional network over a fine voxelisation of the scan. For every point we gather the features of its voxel at all scales and map them to a context vector $c_i$. The context is concatenated to the point embedding, $e_i \leftarrow [e_i, c_i]$, before the projection onto the three planes, so that every plane encoder receives local 3D shape alongside its own view.

### 3.3. Point-linked fusion and class-wise plane routing

The three feature maps live on different grids, and a vertical-plane cell aggregates every point along the axis it drops; broadcasting it into the BEV would mix unrelated objects.

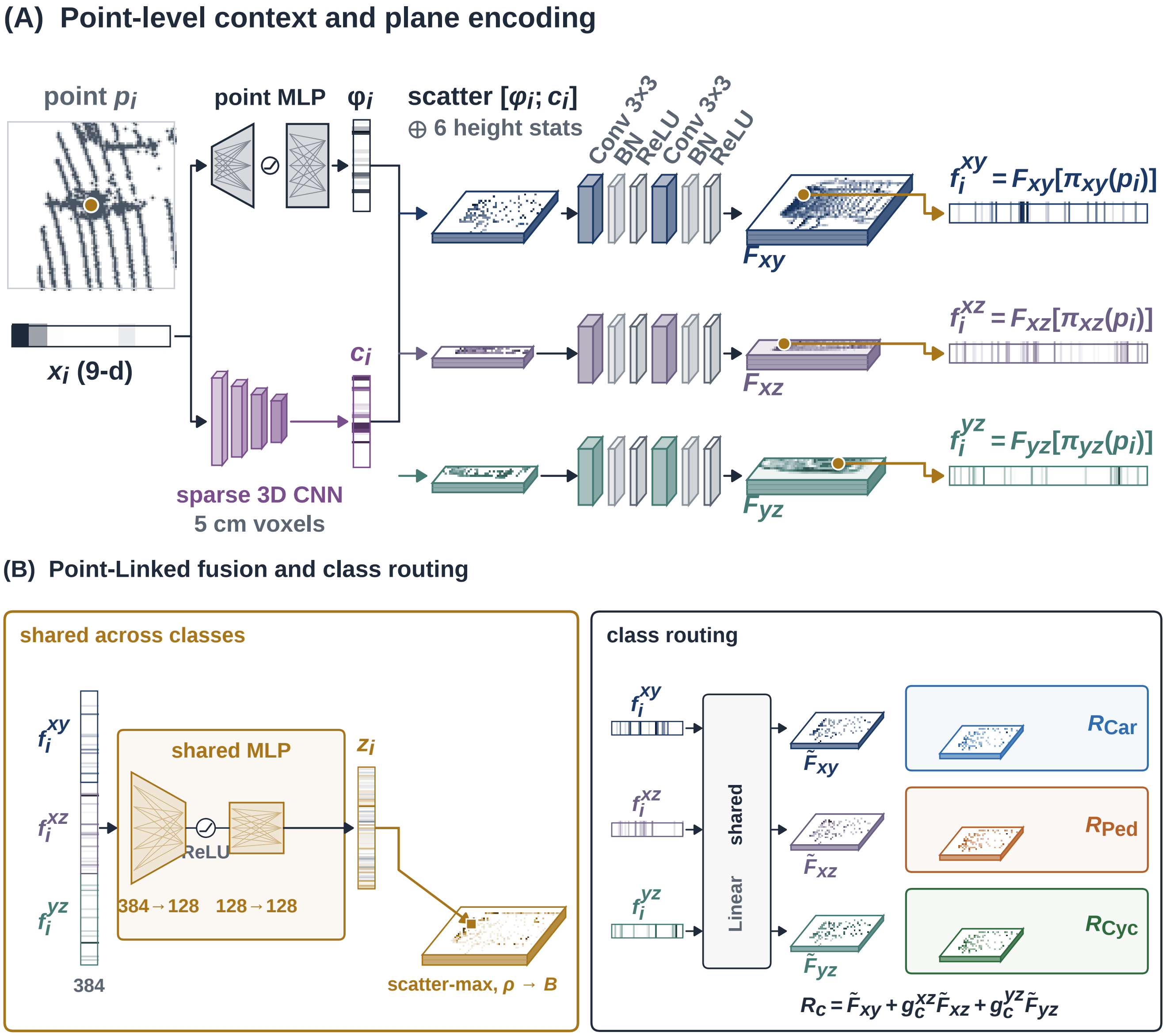

Figure 2. Plane encoding and point-linked fusion. (A) Each point $p_i$ is encoded by the shared point MLP and the sparse 3D branch; the point features, together with the per-cell height statistics, are scattered into the three planes and encoded into $\mathbf{F}_{xy}$, $\mathbf{F}_{xz}$ and $\mathbf{F}_{yz}$. (B) The features at the three projections of $p_i$ are fused by a shared MLP and scattered back to the BEV cell of $p_i$; the same point features form the class-wise routes $\mathbf{R}^c$. All tensors are real activations on KITTI val frame 003490.

We fuse the planes through the points instead, which are the only entities known to belong to the same object in all three views. For point $i$ we read the features of its three cells,

$$\mathbf{t}_i = \psi\big(\big[\mathbf{F}_{xy}(\pi_{xy}(i)),\ \mathbf{F}_{xz}(\pi_{xz}(i)),\ \mathbf{F}_{yz}(\pi_{yz}(i))\big]\big), \tag{1}$$

where $\psi$ is a two-layer MLP shared by all points. The fused BEV feature of cell $u$ is obtained by max-pooling the tokens of the points in that cell and projecting the result,

$$\mathbf{F}_{\mathrm{BEV}}(u) = \rho\Big(\max_{i:\,\pi_{xy}(i)=u} \mathbf{t}_i\Big), \tag{2}$$

with $\rho$ a small MLP and empty cells set to zero. Every BEV cell thus receives, through its own points, the side and front features of exactly those points, and no feature reaches a BEV cell that contains no point of the object.

Different classes need the vertical views to different degrees. Besides $\mathbf{F}_{\mathrm{BEV}}$, we therefore form three per-plane maps $\mathbf{R}_k(u) = \max_{i:\,\pi_{xy}(i)=u} \mathbf{W}\mathbf{F}_k(\pi_k(i))$, $k \in \{xy, xz, yz\}$, with a shared linear map $\mathbf{W}$, and combine

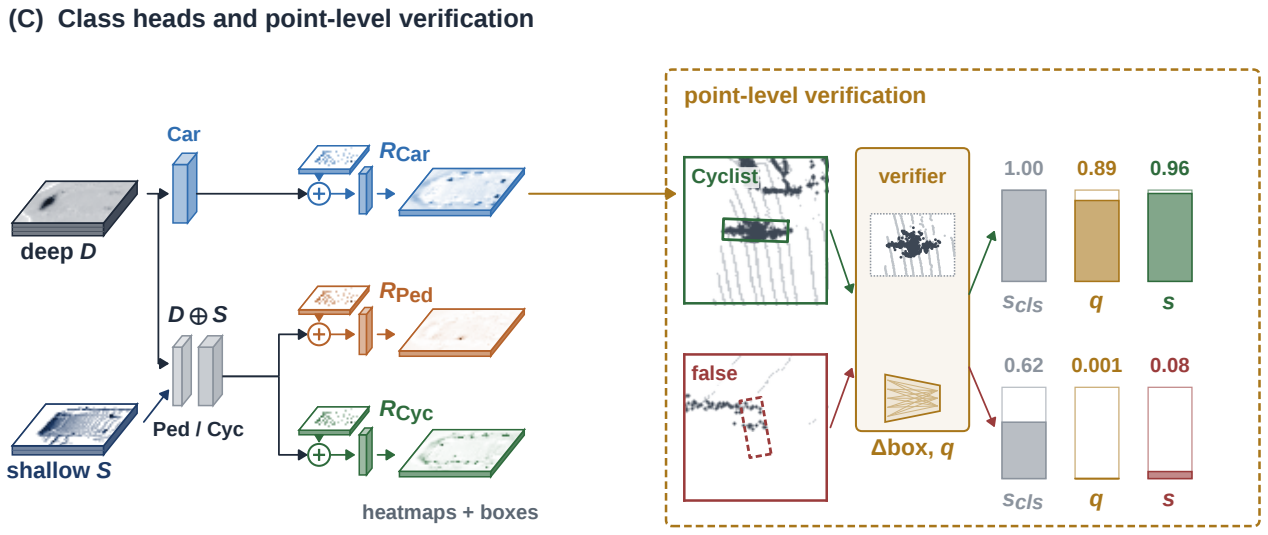

Figure 3. Class heads and point-level verification. The car branch reads the deep BEV feature $\mathbf{D}$; pedestrians and cyclists share a branch on $\mathbf{D}$ and the shallow ground-plane feature $\mathbf{S}$, and each class adds its route $\mathbf{R}^c$. The verifier reads the points inside each candidate and predicts a box residual and a quality $q$: a true cyclist keeps $s = 0.96$, a false candidate with $s_{\text{cls}} = 0.62$ drops to $s = 0.08$. Real candidates on KITTI val frame 003490.

them per class $c$,

$$\mathbf{R}^c = \mathbf{R}_{xy} + g^c_{xz}\,\mathbf{R}_{xz} + g^c_{yz}\,\mathbf{R}_{yz}, \quad g^c_k = \sigma\big(\ell^c_k + \Delta^c_k(\mathbf{F}_{\text{BEV}})\big), \tag{3}$$

where $\ell^c_k$ are learned per-class logits and $\Delta^c_k$ is an optional per-scan correction predicted from the globally pooled $\mathbf{F}_{\text{BEV}}$ (Appendix A).The routes are read through the same point links as the fused feature, so each class receives the vertical views only at cells occupied by points.

## 3.4. Backbone and dense heads

A multi-scale encoder–decoder BEV backbone with squeeze-and-excitation residual blocks processes $\mathbf{F}_{\text{BEV}}$. Global context enters through learned scene tokens conditioned on the globally pooled $\mathbf{F}_{\text{BEV}}$ and broadcast to every cell, giving the deep features $\mathbf{D}$. The head predicts a background logit from $\mathbf{D}$ and one branch per object scale: a car branch on $\mathbf{D}$, and a small-object branch on $\mathbf{D}$ concatenated with shallow features of the ground plane, shared by pedestrians and cyclists. Each class adds its route $\mathbf{R}^c$ to its branch through a zero-initialised projection before predicting a centre heatmap and a box: the sub-cell centre offset, the logarithms of length and width, and the orientation encoded as $(\cos 2\theta, \sin 2\theta)$, which removes the front–back ambiguity of the regression target. Heatmaps are trained with the focal loss and boxes with a Gaussian KL-divergence loss.

## 3.5. Point-level verifier

Dense heads score a box from features around its centre. To check a candidate against the evidence inside it, the verifier takes the top-scoring candidates of each class and enlarges each rotated box. It encodes the points inside the enlarged box, each described by its box-frame position together with its point-linked token $\mathbf{t}_i$ (Eq. 2), so that every point brings its ground, side and front features into the verification; in parallel it samples the deep BEV features $\mathbf{D}$ on a grid inside the box. From the two summaries, the box and the class, it predicts a box residual and a quality $q$, trained to regress the BEV IoU between the *refined* box and its matched ground-truth box. The final score fuses the class score and quality,

$$s = s_{\text{cls}}^{1-\beta_c}\, q^{\beta_c}, \tag{4}$$

with a per-class weight $\beta_c$ selected on the validation split. A candidate with a confident class score but little supporting evidence inside its box is suppressed, as in Fig. 1, where a false cyclist with $s_{\text{cls}} = 0.62$ drops to $s = 0.08$ while a true cyclist keeps $s = 0.96$.

## 3.6. Training

PointLink is trained in two stages. The first stage trains the detector and the verifier jointly with the focal, KL-divergence and verifier losses; verifier gradients are stopped at the shared features, so the verifier learns on the evolving proposals without altering the representation. The second stage follows SE-SSD [40]: an exponential-moving-average teacher predicts on the same augmented scan as the student, and a consistency loss on matched boxes is added together with the ODIoU loss on the ground truth. Implementation details are given in Sec. 4.2; architectural details are listed in Appendix A.

# 4. Experiments

## 4.1. Datasets and metrics

**KITTI.** KITTI [7] provides 7,481 training and 7,518 test LiDAR scans. For development we use the standard split into 3,712 training and 3,769 validation scans, whose two parts come from different drives. We report BEV AP with 40 recall positions ($\text{AP}_{R40}$) at IoU 0.7 for cars and 0.5 for pedestrians and cyclists, for the easy, moderate and hard levels. PointLink predicts BEV boxes with a vertical extent; the image-plane boxes required by the KITTI evaluation, which only determine the difficulty level of each detection, are obtained by projecting the 3D box into the camera. Development results use these projected boxes, which follow the test-server protocol.

**JRDB.** JRDB [23] was recorded by a mobile robot in crowded, predominantly indoor university scenes and contains 54 sequences with 360° LiDAR (27 training, 27 test). Following the official toolkit we use 20 training and 7 validation sequences for development and train the final model on all 27. The benchmark exists in two releases: JRDB 2022 revised the 3D annotations of JRDB 2019, mostly by extending box bottoms to the ground. The official metrics are 3D AP for pedestrians at IoU 0.3, 0.5 and 0.7 and the OSPA-IoU distance (lower is better), computed by the server on pedestrians within 25 m.

## 4.2. Implementation details

**KITTI.** The BEV grid covers 0–70.4 m ahead and $\pm 40$ m sideways with $472 \times 536$ cells (0.149 m). Training has two stages on eight GPUs with a global batch of 32: pre-training for 90 epochs (learning rate $5 \times 10^{-4}$, decayed by 10 after 63 epochs) and self-ensembling [40] for 60 epochs (learning rate $2.5 \times 10^{-4}$, cosine schedule, AdamW with weight decay $10^{-4}$, EMA teacher with decay 0.999, consistency and ODIoU losses with weight 1, consistency ramped up over 15 epochs). Augmentation comprises ground-truth sampling, global rotation, flipping and scaling, an additional $35^\circ$ rotation, local object augmentation and shape-aware augmentation [40] on cars and cyclists. The score-fusion weights $\beta_c$ are 0.85, 0.15 and 0.3 for cars, pedestrians and cyclists, and the verifier residual is applied to cars and cyclists; detections are kept above a score of 0.3 after BEV NMS at IoU 0.2. The test-server model is trained on all 7,481 scans (45 + 30 epochs). At test time each class fuses ten views: the identity, a flip, scalings by 0.95 and 1.05 with and without flip, and rotations by $\pm 5^\circ$ (pedestrians, cyclists) or $\pm 20^\circ$ (cars) with and without flip, fourteen distinct views in total; boxes are merged by class-wise weighted box fusion. Architectural details are listed in Appendix A.

**JRDB.** The grid covers $\pm 25.6$ m around the robot and $-1.2$ to 2.8 m in height with $512 \times 512$ cells (0.1 m). We use full $360^\circ$ rotation augmentation and every second frame for training (30 epochs, step decay after 21). The vertical extent of each pedestrian is predicted by a dense height head. At test time we fuse eight views (identity, flips, and $90^\circ$ rotations), keep detections with score $\geq 0.5$ within 25 m, and apply a monotonic score calibration $s^{0.05}$, which does not change the ranking and hence the AP; all three settings were selected on the validation sequences. For JRDB 2019 we use the same model, trained on the 2022 annotations of the training split, and shift box bottoms and tops by the median offsets between the two releases’ training annotations.

## 4.3. Main results

**KITTI.** Table 1 lists the top entries of the official KITTI BEV leaderboard for each class. PointLink sets the state of the art in moderate BEV AP for pedestrians (52.77) and cyclists (74.59), ahead of the previous best entries, PV-RCNN (50.57) and DSA-PV-RCNN (72.61), by 2.2 and 2.0 points, and ahead of every camera–LiDAR fusion entry. On the hard level the margins grow to 3.3 for pedestrians and 2.2 for cyclists. For cars, PointLink ranks second on the moderate level (90.72) and first on the hard level (87.67).

**JRDB.** On JRDB 2022 (Tab. 2), PointLink ranks first on all four official metrics, with an OSPA of 0.706 and AP of 77.04 / 58.98 / 13.07 at IoU 0.3 / 0.5 / 0.7; at IoU 0.5 and 0.7 it improves the previous best by 10.5 and 5.6 points, the latter a 75% relative gain. On JRDB 2019 (Tab. 3) it ranks first on all three AP metrics (77.07 / 58.37 / 11.24), with gains of 10.3 and 4.1 points at IoU 0.5 and 0.7. The margins grow with the IoU threshold on both releases: the gains come from better-localised boxes rather than from more detections.

## 4.4. Ablation studies

Table 4 adds the components one at a time with the full recipe and three seeds per row. Sparse 3D context adds 4.8 points for pedestrians (+3.2 to +5.9 per seed) and 0.3 for cars, the point-level verifier adds 2.0 points for cars and 1.9 for pedestrians, and self-ensembling adds 0.2 for cars and 0.6 for cyclists. With sparse 3D context present, zeroing both vertical planes leaves cars unchanged and lowers pedestrians by 0.9: the vertical views and the point-level 3D context carry overlapping height information.

**Point-level verifier.** Table 5 isolates the two outputs of the verifier on cars. Its quality score contributes 1.7 points of moderate AP by ranking well-localised boxes above poorly localised ones; the box residual leaves car AP unchanged.

**Grid resolution and a sparse BEV path.** Table 6 reports two variants trained from scratch with the full recipe, each with three seeds. A finer BEV grid (0.1 m instead of 0.149 m) improves pedestrians by 1.1 and cyclists by 2.8 points, consistently across seeds, and leaves cars unchanged. Adding a sparse 3D path to the BEV features improves cyclists by 2.1 points. Fine vertical and spatial structure matters most for thin objects.

## 4.5. Test-time inference

Table 7 compares inference variants of the same full model on the KITTI test server. Fusing 14 views instead of one flip improves hard cars by 2.0, moderate pedestrians by 2.1 and moderate cyclists by 2.9 points, and moderate cars by 0.25, although the same fusion improved moderate cars by 1.6 points on the validation split. A three-model ensemble likewise improves hard cars (+1.6) and cyclists (+3.1) and leaves moderate cars unchanged. Sec. 4.6 explains why averaging leaves moderate cars unchanged.

## 4.6. Analysis of car localisation

**Where is the error?** We replace one property of every matched detection by the ground truth and re-evaluate (Tab. 8). The backbone recalls 98.5% of moderate cars at BEV IoU 0.5; the remaining loss lies in localisation (perfect boxes: $+5.6$) and ranking (true positives above false positives: $+4.1$). Within localisation, the centre accounts for $+3.2$ and the orientation for nothing. The pattern is identical for four models (two architectures, two seeds each).

**Why the centre?** Table 9 splits the centre error of matched detections along and across the ground-truth heading. Along the car, the error is about twice as large and grows with range, reaching 0.32–0.35 m at the 90th per-centile beyond 30 m, while its mean stays close to zero. 71% of the detections with IoU between 0.5 and 0.7 lie beyond 30 m, and 64% of them would exceed 0.7 with the correct centre. Beyond 30 m the scan typically covers one or two faces of a car, which fixes its lateral position but leaves its extent along the heading ambiguous.

Table 1. Bird's-eye-view detection on the KITTI *test* set: top entries of the official leaderboard for each class, ranked by moderate $AP_{R40}$ (accessed 2026-11-17). ‡ also uses camera images. **Shaded bold**: best; underline: second best.

| Car | | | | Pedestrian | | | | Cyclist | | | |
|---|---|---|---|---|---|---|---|---|---|---|---|
| Method | Easy | Mod. | Hard | Method | Easy | Mod. | Hard | Method | Easy | Mod. | Hard |
| SE-SSD [40] | **95.68** | **91.84** | 86.72 | PV-RCNN [27] | 59.86 | 50.57 | 46.74 | DSA-PV-RCNN [1] | 83.93 | 72.61 | 65.82 |
| PV-RCNN [27] | 94.98 | 90.65 | 86.14 | VMVS‡ [14] | **60.34** | 50.34 | 46.45 | BtcDet [34] | 84.48 | 71.76 | 64.70 |
| DSA-PV-RCNN [1] | 92.42 | 90.13 | 85.93 | AVOD-FPN‡ [13] | 58.49 | 50.32 | 46.98 | PointPainting‡ [22] | 83.91 | 71.54 | 62.97 |
| CIA-SSD [39] | 93.74 | 89.84 | 82.39 | PointPainting‡ [22] | 58.70 | 49.93 | 46.29 | RangeIoUDet [18] | **85.99** | 71.49 | 63.62 |
| 3D-CVF‡ [37] | 93.52 | 89.56 | 82.45 | Part-$A^2$ [26] | 59.04 | 49.81 | 45.92 | SPG-mini [33] | 82.66 | 70.09 | 63.61 |
| SASA [3] | 92.87 | 89.51 | 86.35 | F-PointNet‡ [24] | 57.13 | 49.57 | 45.48 | PV-RCNN [27] | 82.49 | 68.89 | 62.41 |
| BtcDet [34] | 92.81 | 89.34 | 84.55 | F-ConvNet‡ [30] | 57.04 | 48.96 | 44.33 | F-ConvNet‡ [30] | 84.16 | 68.88 | 60.05 |
| Point-GNN [28] | 93.11 | 89.17 | 83.90 | PointPillars [15] | 57.60 | 48.64 | 45.78 | Part-$A^2$ [26] | 83.43 | 68.73 | 61.85 |
| SPG-mini [33] | 92.80 | 89.12 | 86.27 | Point-GNN [28] | 55.36 | 47.07 | 44.61 | Point-GNN [28] | 81.17 | 67.28 | 59.67 |
| SPG [33] | 94.33 | 88.70 | 85.98 | SCNet [31] | 56.87 | 46.73 | 42.74 | PointRCNN [25] | 82.56 | 67.24 | 60.28 |
| **PointLink (ours)** | 94.00 | 90.72 | **87.67** | **PointLink (ours)** | 59.56 | **52.77** | **50.25** | **PointLink (ours)** | 85.37 | **74.59** | **68.04** |

Table 2. 3D pedestrian detection on the JRDB 2022 *test* set (official leaderboard, ranked by OSPA). * anonymous submission; ‡ camera only. **Shaded bold**: best; underline: second best.

| Method | OSPA↓ | $AP_{0.3}$ | $AP_{0.5}$ | $AP_{0.7}$ |
|---|---|---|---|---|
| RPEA [8] | 0.707 | 74.45 | 45.41 | 5.17 |
| DRFDFF* | 0.707 | 76.11 | 48.13 | 6.44 |
| DCCLA [9] | 0.711 | 76.75 | 48.13 | 7.31 |
| HTMNet* | 0.721 | 74.93 | 48.53 | 7.46 |
| PiFeNet [16] | 0.761 | 70.72 | 39.84 | 4.59 |
| PointPillars [15] | 0.778 | 69.21 | 33.68 | 2.21 |
| BEVDepth‡ [17, 29] | 0.804 | 24.84 | 2.70 | 0.02 |
| **PointLink (ours)** | **0.706** | **77.04** | **58.98** | **13.07** |

Table 3. 3D pedestrian detection on the JRDB 2019 *test* set (official leaderboard). * anonymous submission; ‡ also uses camera images. **Shaded bold**: best; underline: second best.

| Method | OSPA↓ | $AP_{0.3}$ | $AP_{0.5}$ | $AP_{0.7}$ |
|---|---|---|---|---|
| DCCLA [9] | **0.557** | 76.28 | 47.44 | 7.05 |
| DRFDFF* | 0.560 | 75.99 | 48.07 | 6.56 |
| HTMNet* | 0.570 | 74.88 | 48.05 | 7.13 |
| RPEA [8] | 0.572 | 76.91 | 46.08 | 5.30 |
| LumiNet* | 0.572 | 76.15 | 46.31 | 5.37 |
| Person-MinkUNet [12] | 0.582 | 76.35 | 42.02 | 2.65 |
| EPNet‡ [10] | 0.653 | 63.59 | 17.05 | 0.60 |
| EPNet++‡ [20] | 0.655 | 66.63 | 18.66 | 0.67 |
| PiFeNet [16] | 0.660 | 74.28 | 42.62 | 4.89 |
| TANet++ [21] | 0.732 | 63.92 | 27.99 | 1.84 |
| F-PointNet‡ [24] | 0.764 | 38.21 | 6.38 | 0.08 |
| **PointLink (ours)** | 0.562 | **77.07** | **58.37** | **11.24** |

Table 4. Component ablation on KITTI val (BEV $AP_{R40}$ moderate, projected image boxes, mean of three seeds, same recipe). V: vertical planes; S3D: sparse 3D context; SE: self-ensembling; Ver.: point-level verifier at inference.

| V | S3D | SE | Ver. | Car | Ped. | Cyc. |
|---|---|---|---|---|---|---|
| ✓ | | | ✓ | 90.71 | 69.55 | 68.77 |
| ✓ | | ✓ | ✓ | 90.88 | 68.88 | 70.72 |
| ✓ | ✓ | | ✓ | 90.98 | **74.07** | 68.42 |
| | ✓ | ✓ | ✓ | 91.15 | 72.73 | **70.95** |
| ✓ | ✓ | ✓ | | 89.20 | 71.72 | 68.43 |
| **PointLink (full)** | | | | **91.22** | 73.65 | 69.02 |

Table 5. Point-level verifier on KITTI val cars (BEV $AP_{R40}$, placeholder image boxes).

| Residual | Quality | Easy | Mod. | Hard |
|---|---|---|---|---|
| | | 93.23 | 88.92 | 87.86 |
| ✓ | | 93.26 | 89.16 | 88.12 |
| | ✓ | 94.64 | 90.82 | 88.51 |
| ✓ | ✓ | **94.65** | **90.86** | **88.56** |

Table 6. Variants on KITTI val (BEV $AP_{R40}$ moderate, projected image boxes, mean of three seeds).

| Variant | Car | Ped. | Cyc. |
|---|---|---|---|
| PointLink + sparse BEV path (stage 2) | **91.23** | 73.21 | 71.13 |
| PointLink, 0.1 m grid | 91.13 | **74.76** | **71.86** |
| **PointLink** (0.149 m grid) | 91.22 | 73.65 | 69.02 |

**An error in the observation.** Table 10 lists reme-dies, each against a control trained or evaluated identically. Methods that average correlated predictions—test-time augmentation, ensembling and voting over neighbouring heatmap cells—share the error they average over; a finer grid cannot add information that the scan does not contain; a range-simulation augmentation that moves near cars outward along their sensor ray with scan-like thinning, and a refiner that reads the point profile in each box, leave the ambiguity in place. The remaining car error is a property of the observation of distant cars.

Table 7. Inference variants of the same full model on the KITTI *test* set (official server, BEV $AP_{R40}$; pedestrians and cyclists: moderate). **Shaded bold**: best; <u>underline</u>: second best.

| | Car | | | Ped. | Cyc. |
|---|---|---|---|---|---|
| Variant | Easy | Mod. | Hard | Mod. | Mod. |
| Single model, flip TTA | <u>94.01</u> | <u>90.47</u> | 85.71 | 50.71 | 71.73 |
| 3-model ensemble, flip TTA | **94.07** | 90.45 | <u>87.31</u> | <u>50.77</u> | **74.87** |
| **Single model, 14-view TTA** | 94.00 | **90.72** | **87.67** | **52.77** | <u>74.59</u> |

Table 8. Oracle decomposition on KITTI val cars: moderate BEV $AP_{R40}$ gained when one error source is removed. Base: 90.86.

| Oracle | $\Delta$ Mod. |
|---|---|
| Whole box (matched at IoU $\geq$ 0.5) | +5.55 |
| centre only | +3.17 |
| size only | +0.30 |
| orientation only | +0.00 |
| cars beyond / within 30 m | +3.01 / +2.31 |
| Ranking (true above false positives) | +4.14 |
| Unmatched false positives removed | +2.40 |
| Class confusion removed | +0.00 |
| Not recoverable (100 − whole-box oracle) | 3.58 |

Table 9. Centre error of matched cars on KITTI val (metres, along / across the ground-truth heading).

| Range | along p50 / p90 | across p50 / p90 | IoU 0.5–0.7 |
|---|---|---|---|
| 0–15 m | 0.050 / 0.152 | 0.027 / 0.067 | 1.9% |
| 15–30 m | 0.074 / 0.222 | 0.033 / 0.092 | 2.2% |
| 30–45 m | 0.113 / 0.323 | 0.055 / 0.146 | 7.6% |
| $>$45 m | 0.126 / 0.347 | 0.087 / 0.210 | 14.7% |

**Scene leakage in refiner evaluation.** Learned second stages are often validated by cross-validation on held-out detections. On KITTI, splitting the validation frames into folds by frame index suggested a gain of $+3.5$ moderate AP for our point-profile refiner; with folds split by drive, so that no scene appears in both, the same refiner lost 1.7 to 3.0 points. Neighbouring frames of a drive show the same parked cars, which a refiner can memorise. Drive-level splits are required for any such evaluation.

Table 10. Remedies for car localisation: change in moderate car BEV $AP_{R40}$ against a matched control.

| Remedy | $\Delta$ Car Mod. |
|---|---|
| 14-view TTA (val / *test*) | +1.6 / *+0.25* |
| Ensemble of models (val / *test*) | +1.6 / *−0.02* |
| Neighbourhood box voting | +0.00 |
| 0.1 m grid (3 seeds) | −0.09 |
| Range-simulation augmentation | +0.05 |
| Point-profile refiner | +0.3 |
| Car-only training (1 seed) | +0.3 |

## 5. Conclusion

We presented PointLink, a single-LiDAR detector that brings vertical structure into the bird's-eye view through the points themselves. The scan is described on the ground plane and two vertical planes, enriched by a sparse 3D context; every point links the three plane cells it falls into, and the fused point tokens are scattered back onto the BEV grid, with class-wise routes from the vertical views. A point-level verifier then refines and rescores every candidate from the raw points inside its box. PointLink achieves state-of-the-art results on two official test leaderboards that share almost nothing beyond the task. On KITTI, recorded from a car on public roads, it sets the best moderate BEV AP for pedestrians (52.77) and cyclists (74.59), ahead of all LiDAR-only and camera–LiDAR fusion entries, and the best hard BEV AP for cars (87.67). On JRDB, recorded from a mobile robot in crowded, predominantly indoor scenes with a different sensor, it ranks first on all official metrics of JRDB 2022 and on all AP metrics of JRDB 2019, raising 3D AP at IoU 0.5 by more than ten points on both. Leading both benchmarks with one design shows that injecting height through the points generalises across sensors, platforms and environments, and the margins at strict IoU show that the gain comes from precise localisation of thin, articulated objects. Our analysis of car localisation traces the remaining error to the length ambiguity of distant cars observed on one or two faces, an error that prediction averaging cannot remove. Resolving it requires evidence beyond a single scan, such as temporal aggregation over consecutive sweeps, which the point-linked design accommodates directly. Finally, we showed that frame-level cross-validation overstates learned refiners on KITTI, and that drive-level splits are needed to evaluate them.

**LLM Usage Declaration*** We used an LLM-based assistant: Polishing the paper writing. The research idea, the experimental design and all decisions were made by the authors, who reviewed and verified every result, figure and sentence. All reported numbers come from our own runs and evaluation code.

# PointLink: Where Should Height Enter a BEV Detector?

Supplementary Material

## A. Architecture details

*Note on references.* The main paper and this document are compiled separately; the references printed as “Appendix ??” in the main paper (Secs. 3.3 and 3.6, Sec. 4.2) all refer to this section.

Table S1 lists the modules of the KITTI model with their parameter counts; the full detector has 4.57 M parameters. All numbers in this section refer to the KITTI configuration.

**Input.** The detection range is $x \in [0, 70.4]$ m, $y \in [-40, 40]$ m and $z \in [-3, 1]$ m, restricted to points inside the camera field of view. The ground plane has $472 \times 536$ cells of 0.149 m; the two vertical planes share this discretisation along $x$ and $y$ and add 40 height bins of 0.1 m, giving $40 \times 472$ cells for $xz$ and $40 \times 536$ cells for $yz$.

**Point descriptor.** Every point $p_i = (x_i, y_i, z_i, r_i)$ is described by the 9-d vector

$$\mathbf{x}_i = \left(x_i,\, y_i,\, z_i,\, r_i,\, x_i - x^c,\, y_i - y^c,\, z_i - \bar{z},\, x_i - \bar{x},\, y_i - \bar{y}\right), \tag{5}$$

where $(x^c, y^c)$ is the centre of the BEV cell of $p_i$ and $(\bar{x}, \bar{y}, \bar{z})$ is the mean position of the points in that cell. The shared point MLP maps $\mathbf{x}_i$ to $\phi_i \in \mathbb{R}^{32}$.

**Cell statistics.** Each cell of each plane carries six statistics of its points: the mean, minimum, maximum and standard deviation of the coordinate the plane drops ($z$ for $xy$, $y$ for $xz$, $x$ for $yz$), the mean intensity, and the occupancy $\min(n/10, 1)$ for $n$ points. The statistics are concatenated with the max-pooled point embeddings of the cell.

**Sparse 3D context.** The sparse branch voxelises the scan at $5 \times 5 \times 10$ cm. A voxel is initialised with the normalised mean position of its points, their mean intensity and $\log(1 + n)/3$. Four sparse convolutional stages with 16, 32, 64 and 64 channels operate at strides 1, 2, 4 and 8. For every point, the features of its voxel at all four scales are gathered and projected to the context vector $c_i \in \mathbb{R}^{32}$, which is concatenated to $\phi_i$ before the plane projection. On KITTI val frame 003490, the four stages hold 15.6 k, 10.2 k, 5.1 k and 2.2 k active voxels.

**Plane encoders and point-linked fusion.** The three plane encoders have identical architecture and separate weights (228.6 k parameters each), each a stack of $3 \times 3$ convolutions with batch normalisation and ReLU producing 128 channels. The fusion MLP $\psi$ of Eq. (1) maps the 384-d concatenation of the three plane features at $p_i$ to 128-d with two layers; $\rho$ of Eq. (2) projects the max-pooled tokens to the 128-channel BEV feature $F_{\text{BEV}}$.

**Class-wise plane routing.** The per-plane maps $\mathbf{R}_k$ of Eq. (3) apply a shared bias-free linear map $\mathbf{W}$ ($128 \to 128$, initialised as the identity) to the plane features $\mathbf{F}_k(\pi_k(i))$ gathered at every point and max-pool the result over the points of each BEV cell; cells without points are zero. Each gate $g_k^c = \sigma(\ell_k^c + \Delta_k^c(\mathbf{F}_{\text{BEV}}))$, $c \in \{\text{Car}, \text{Ped}, \text{Cyc}\}$, $k \in \{xz, yz\}$, combines a learned logit $\ell_k^c$ with a per-scan correction: $\mathbf{F}_{\text{BEV}}$ is averaged over all cells to a 128-d vector, and one linear layer maps this vector to the six corrections $\Delta_k^c$ (three classes, two vertical planes). The correction layer is initialised at zero, so training starts from the class logits alone. Each class branch of the dense head adds its route $\mathbf{R}^c$ through a bias-free $1 \times 1$ convolution ($128 \to 64$) initialised at zero, so the routes enter the detector without perturbing it at initialisation.

**Backbone and dense heads.** The BEV backbone is a multi-scale encoder–decoder with squeeze-and-excitation residual blocks (2.27 M parameters including the scene-token projection). Scene tokens are four learned 128-d embeddings conditioned on the pooled $F_{\text{BEV}}$. The car branch and the shared pedestrian/cyclist branch each predict a centre heatmap and six box parameters per cell: the two components of the sub-cell centre offset, $\log l$, $\log w$, and $(\cos 2\theta, \sin 2\theta)$.

**Point-level verifier.** The verifier takes the top 64 / 48 / 32 candidates of each class during training and the top 100 at inference (class score $\geq 0.05$). Each rotated box is enlarged by 0.40 / 0.30 / 0.30 m for car / pedestrian / cyclist, and up to 96 points inside the enlarged box are encoded. A point is described by its position in the box frame and its point-linked token $t_i$ projected to 32-d; a point MLP with 128 hidden units and max pooling summarises the points. In parallel, the deep BEV features $D$ are bilinearly sampled on a $6 \times 6$ grid inside the box and projected to 32-d per sample. A 256-d trunk combines both summaries with the box and class and outputs, per class, a five-parameter box residual and the quality $q$. Candidates with IoU above 0.25 / 0.15 / 0.15 with a ground-truth box are positives for the residual loss; $q$ regresses the BEV IoU between the refined box and its matched ground truth. The residual is applied

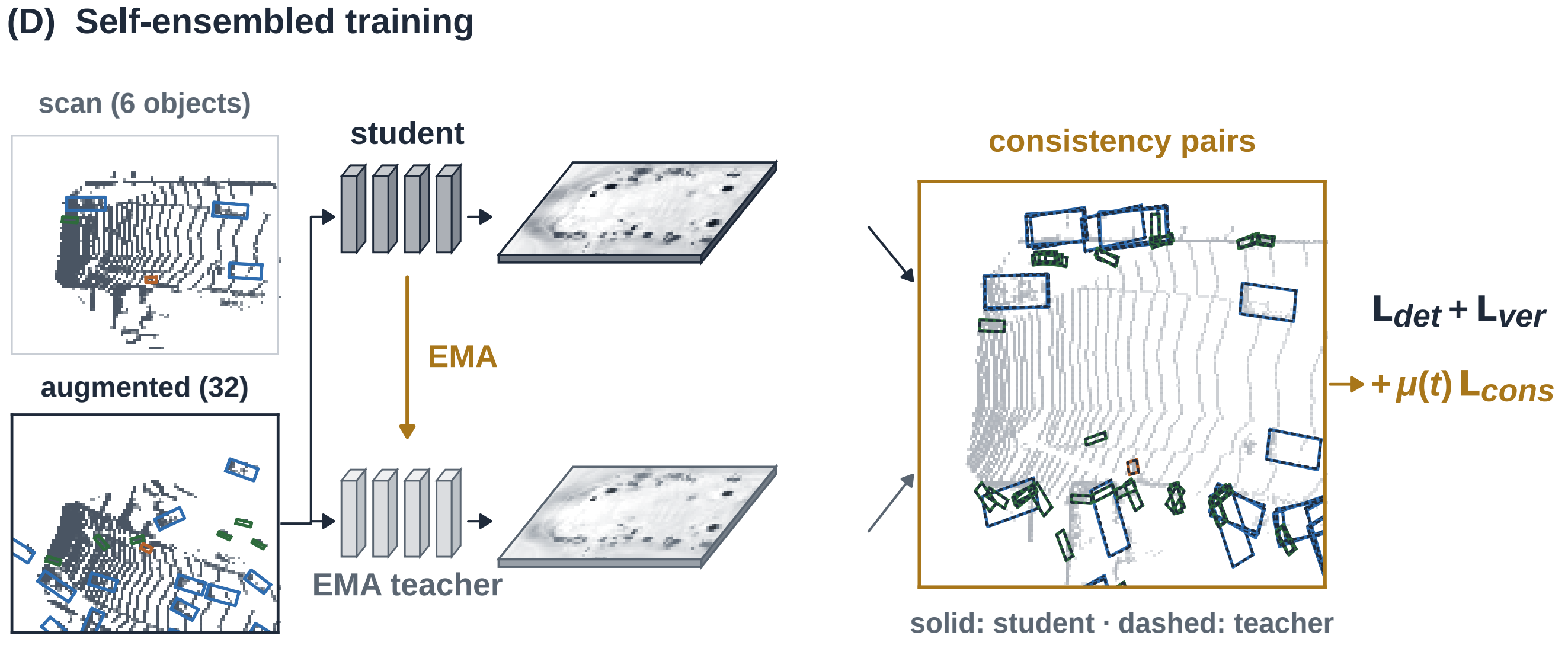

Figure 4. Self-ensembled training. The student and the EMA teacher predict on the same augmented scan; matched boxes (solid: student, dashed: teacher) give the consistency loss, ramped up by $\mu(t)$.

| Module | Parameters |
| --- | --- |
| Point MLP ($\mathbf{x}_i \rightarrow \phi_i$) | 1.5 k |
| Sparse 3D context (4 stages + projection) | 693.1 k |
| Plane encoders $xy$, $xz$, $yz$ ($3 \times 228.6$ k) | 685.8 k |
| Point-linked fusion ($\psi$, $\rho$) | 115.3 k |
| Scene tokens | 17.0 k |
| BEV backbone | 2269.3 k |
| Shallow ground-plane features | 147.6 k |
| Dense heads | 182.5 k |
| Car centre refinement | 72.6 k |
| Point-level verifier | 339.0 k |
| Class-wise plane routing ($\mathbf{W}$, $\ell$, $\Delta$, class projections) | 41.7 k |
| Remaining layers | 1.1 k |
| Total | 4566.7 k |

Table S1. Parameters of the KITTI model.

to cars and cyclists, and the fusion weights of Eq. (4) are $\beta_c = 0.85 / 0.15 / 0.30$.

## B. Training details

**Stage 1.** The detector and the verifier are trained jointly from scratch for 90 epochs on eight GPUs with a global batch of 32, Adam with learning rate $5 \times 10^{-4}$ and weight decay $10^{-4}$, decayed by a factor of 10 after epoch 63. Heatmaps use the focal loss and boxes a Gaussian KL-divergence loss. Verifier gradients are stopped at the shared features.

**Stage 2.** Self-ensembling continues from stage 1 for 60 epochs with Adam, learning rate $2.5 \times 10^{-4}$ and a cosine schedule. The EMA teacher (decay 0.999) predicts on the same augmented scan as the student. Student and teacher boxes are paired at heatmap peaks where both class scores exceed 0.3 and their BEV IoU exceeds 0.7; the consistency loss on these pairs and the ODIoU loss ($\gamma = 1.25$) on the ground truth both have weight 1, with the consistency weight ramped up over the first 15 epochs.

**Augmentation.** Ground-truth sampling inserts up to 20 cars and 6 cyclists per scan from the training database. Global augmentation applies rotation, flipping and scaling, plus an additional rotation of up to $35^\circ$. Local object augmentation perturbs individual boxes, and shape-aware augmentation [40] is applied to cars and cyclists.

**Test server.** The test-server model repeats both stages on all 7,481 training scans (45 + 30 epochs) and uses the 14-view fusion described in Sec. 4.2 of the main paper.

## C. Qualitative results

Figure S1 shows KITTI val frames with the predictions of the final model, trained on the train split, from a single forward pass. The top row shows dense scenes in which every labelled object within the $30 \times 35$ m window is detected without false positives. The bottom row shows the typical failures. In #005881, three pedestrians standing next to a parked car are missed. In #003464 and #002160, groups of pedestrians and cyclists produce confusions between the two classes and false positives inside the groups. In #001893, two parked cars in a row along the left kerb are missed.

Figure S2 shows six JRDB val scenes with the model trained on the training sequences only. In the crowded tressider scene, 65 of 82 labelled people within 10 m are detected; the misses lie in the densest groups.

## D. Learned representations

Figure S3 shows the activations of the final KITTI model on three val frames: a cyclist scene, a crowded pedestrian scene and a street lined with parked cars. The ground-plane feature $|F_{xy}|$ responds to all occupied cells. The side and front planes $|F_{xz}|$ and $|F_{yz}|$ resolve the vertical extent of the scene; vertical structures such as people, poles and car flanks form distinct columns that are absent in the ground plane. The point-linked feature $|B|$ is shown at the cells that contain points, the only cells that receive point tokens in Eq. (2). The first principal component of the 32-d sparse 3D context varies with the local 3D shape around each point and differs between the ground, vertical surfaces and objects. The class heatmaps peak at the labelled objects.

## E. Car localisation error

Figure S4 extends the analysis of Sec. 4.6 of the main paper. Over 7,757 moderate val cars matched at IoU $\geq 0.5$, the centre error along the ground-truth heading is about twice the error across it at every range, and its 90th percentile grows from 0.15 m at 10 m to 0.41 m beyond 50 m (Fig. S4a). The share of matched cars with IoU between 0.5 and 0.7 rises from 1.9 % within 15 m to 15.0 % beyond 45 m, and the ground-truth centre lifts 59–79 % of these near-misses above 0.7 (Fig. S4b). The examples in Fig. S4c show the mechanism: beyond 30 m the scan covers the rear or one flank of the car, the predicted box is placed correctly across the heading, and its position along the heading is off by 0.8–1.0 m. With the ground-truth centre, the IoU of these detections rises from 0.52–0.59 to 0.75–0.91.

## F. Point-level verifier and unlabelled cars

Figure S5a–c plots the class probability $s_{cls}$ against the verifier quality $q$ for every candidate with fused score $\geq 0.05$ on KITTI val, labelled by BEV IoU with the ground truth. The two factors carry different information. True positives concentrate at high $s_{cls}$ and high $q$; false positives spread over the full range of $s_{cls}$ but stay at low $q$. Among candidates with $s_{cls} \geq 0.5$ that overlap no labelled object, the fused score of Eq. (4) removes 63 % of cars, 28 % of pedestrians and 92 % of cyclists from the detections above 0.3, while it removes 0.9 %, 0.2 % and 3.5 % of the true positives with $s_{cls} \geq 0.5$. The effect is largest for cyclists: 52 k cyclist candidates with fused score $\geq 0.05$ overlap no labelled object, against 721 true positives.

Figure S5d shows the highest-scoring car detections within 35 m that match no KITTI label, one per drive. Seven of the eight are cars: cars truncated by the image border (#004513, #000354), cars partly occluded in parked rows or traffic (#005431, #005465, #000201, #000443) and an unoccluded car at 33 m (#001270). The KITTI evaluation counts these detections as false positives.

## G. LLM Usage Statement

We used an LLM-based assistant(Claude): Polishing the paper writing. The research idea, the experimental design and all decisions were made by the authors, who reviewed and verified every result, figure and sentence. All reported numbers come from our own runs and evaluation code.

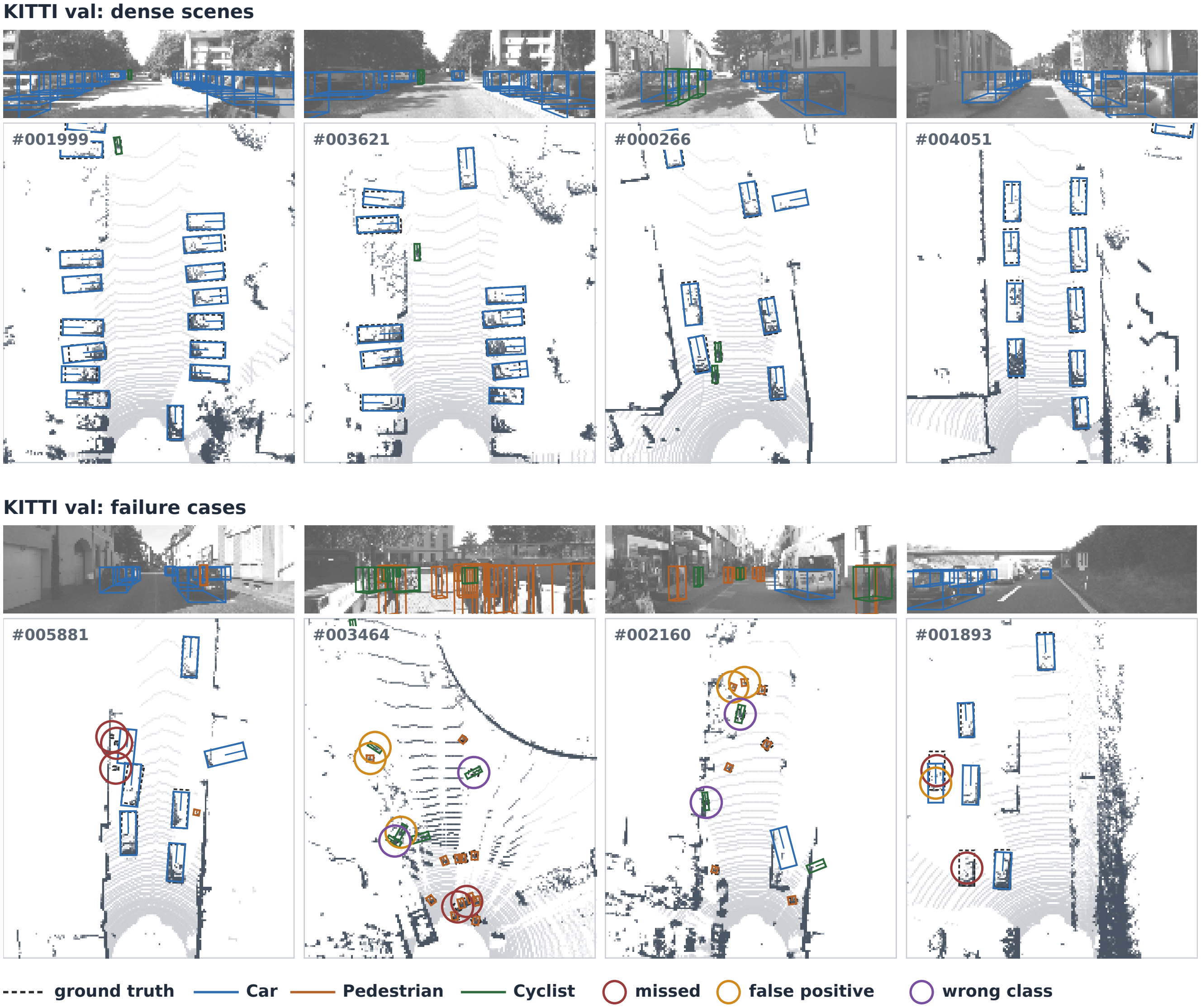

Figure S1. KITTI val, final model (train split), single forward pass, score threshold 0.3. Camera images show the projected predictions; BEV panels show LiDAR points, ground truth (dashed) and predictions (solid, with heading). Bottom row: circles mark missed ground-truth objects (red), false positives with score $\geq 0.5$ outside Van and DontCare regions (orange) and detections of the wrong class (purple).

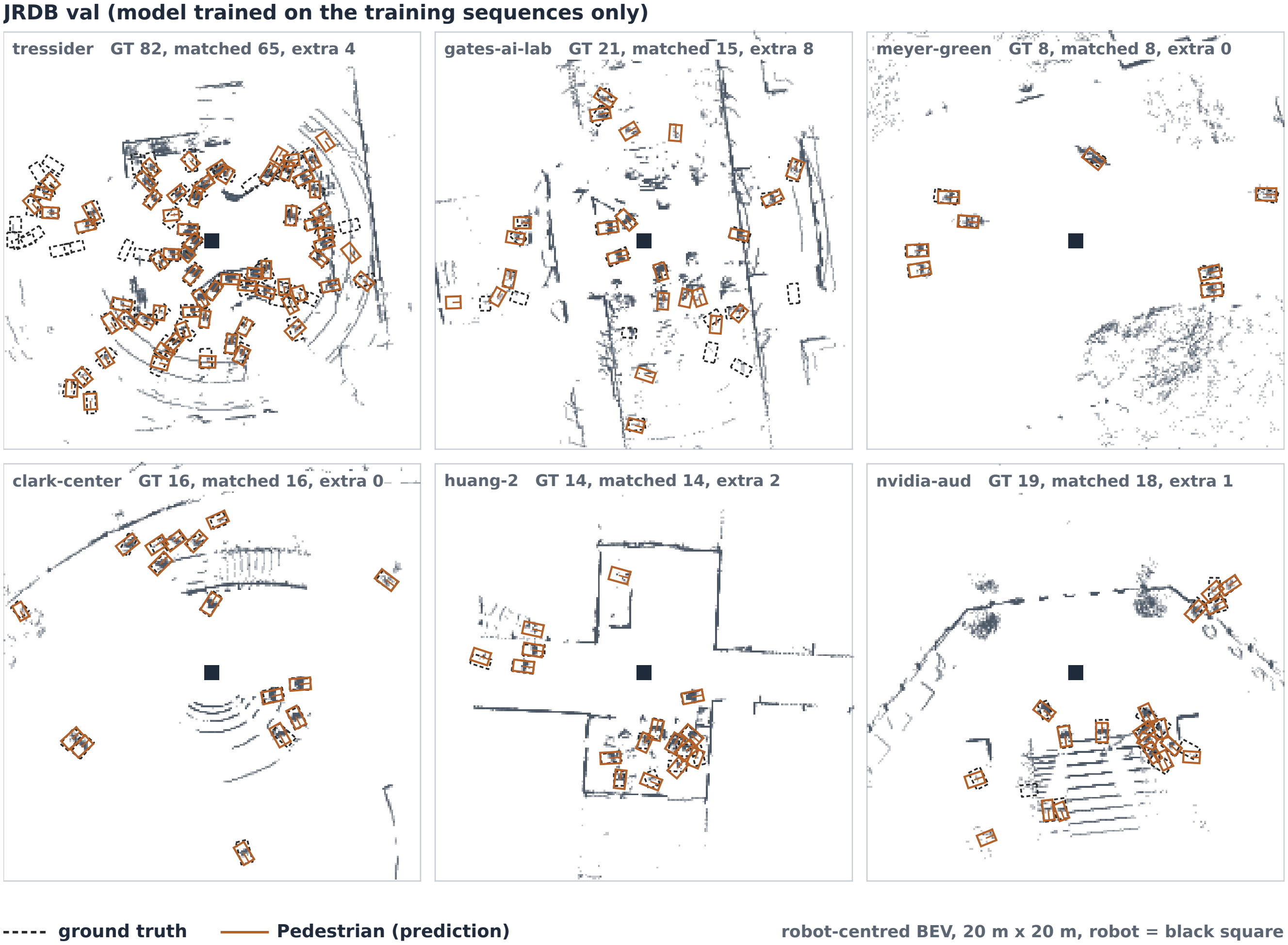

Figure S2. JRDB val, model trained on the training sequences only, score threshold 0.5, pedestrians within 10 m of the robot. Counts give the labelled people, those matched by a prediction, and the additional predictions.

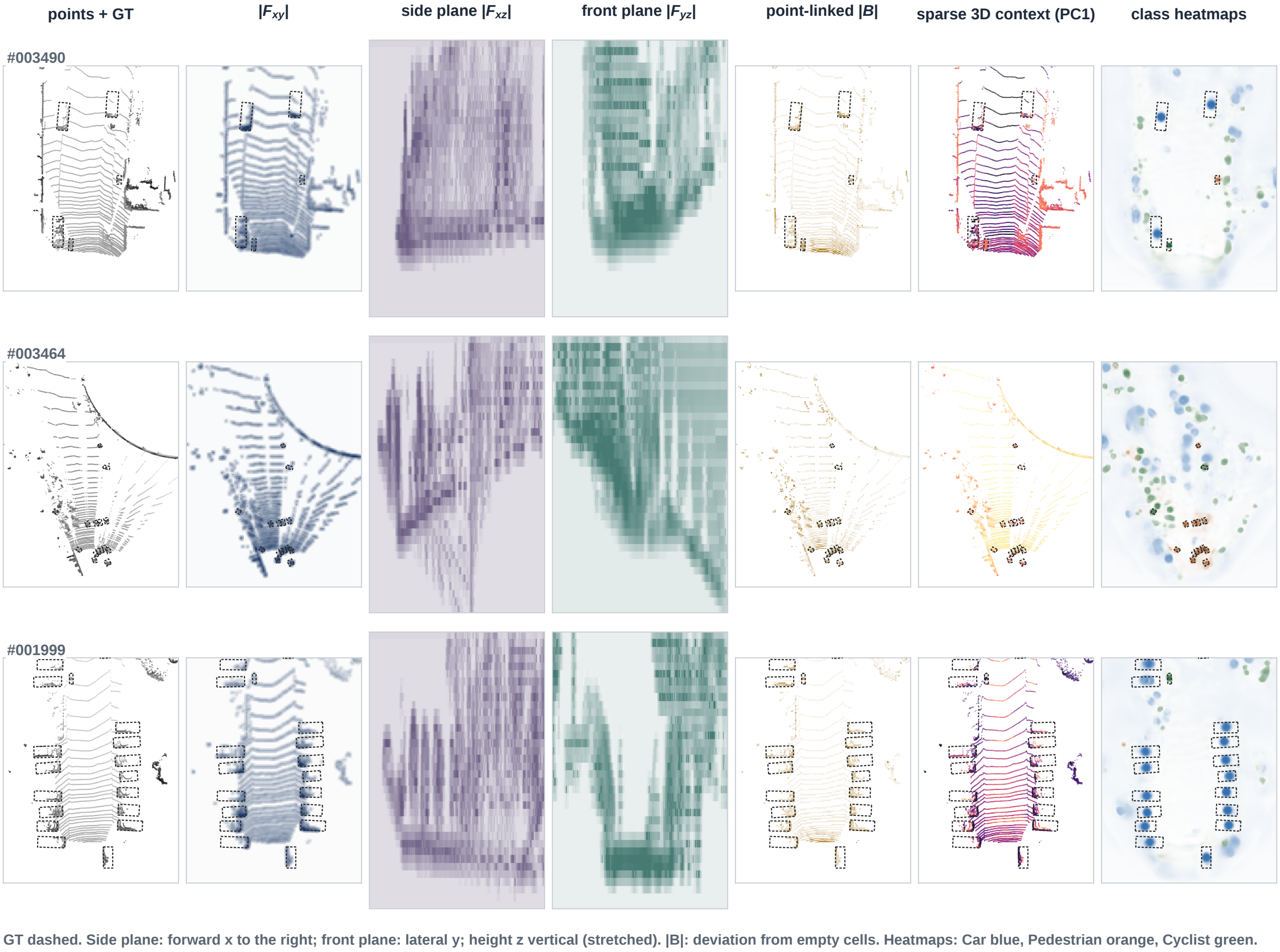

Figure S3. Real activations of the final KITTI model on val frames 003490, 003464 and 001999 (BEV crop $36 \times 28$ m, forward up). From left: LiDAR points with ground truth; feature magnitude of the ground plane, the side plane ($x$ horizontal, height vertical) and the front plane ($y$ horizontal, height vertical); magnitude of the point-linked BEV feature relative to empty cells; first principal component of the 32-d sparse 3D context per point; class heatmaps.

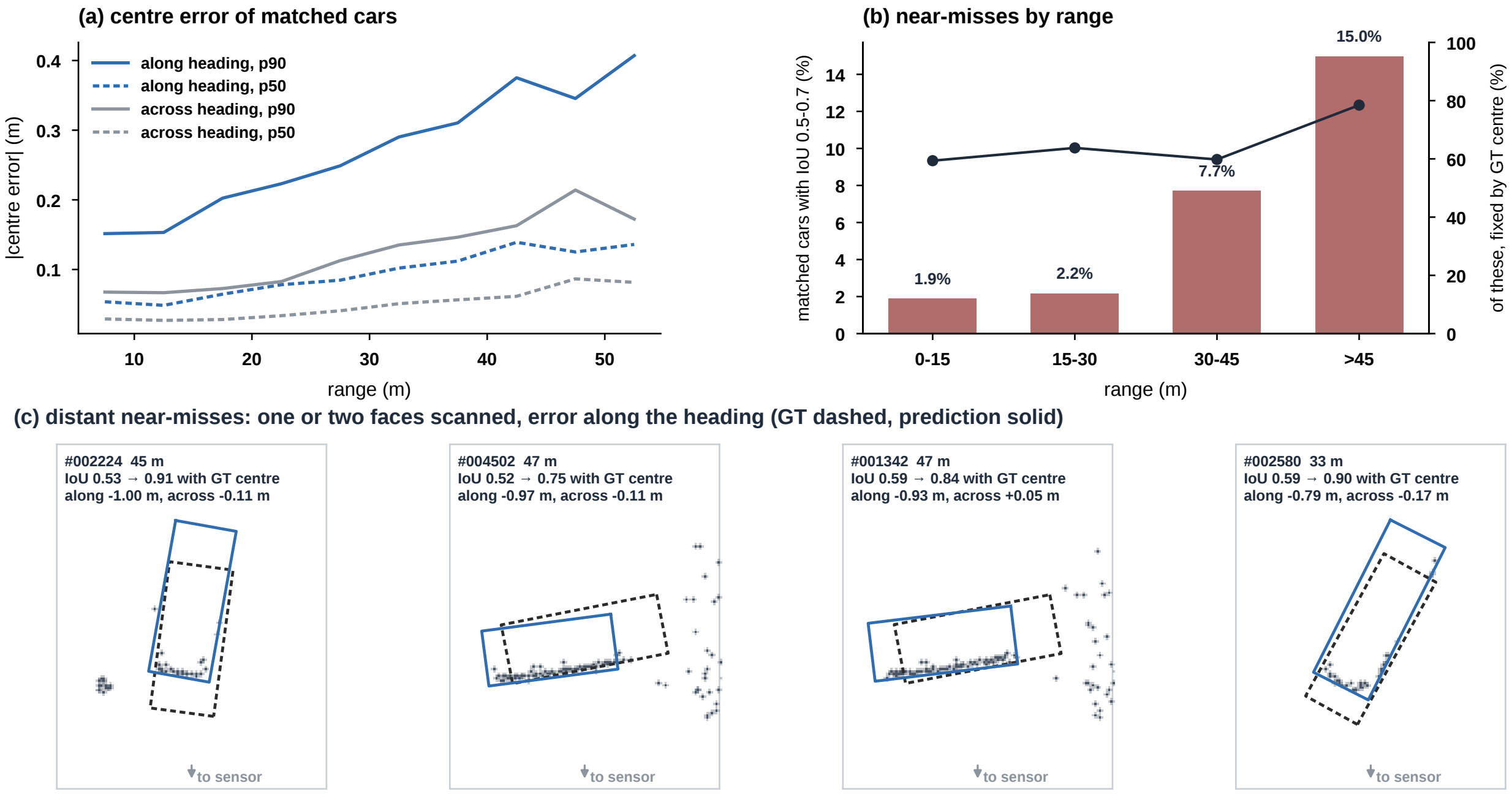

Figure S4. Car localisation on KITTI val (final model, single pass, moderate cars matched at IoU $\geq 0.5$). (a) Median and 90th percentile of the absolute centre error along and across the ground-truth heading, in 5 m range bins. (b) Share of matched cars with IoU 0.5–0.7 per range bin (bars) and the share of these that exceed IoU 0.7 when the predicted centre is replaced by the ground-truth centre (line). (c) Distant near-misses: LiDAR points above ground within 4 m of the car, ground truth (dashed) and prediction (solid), rotated so that the sensor lies below.

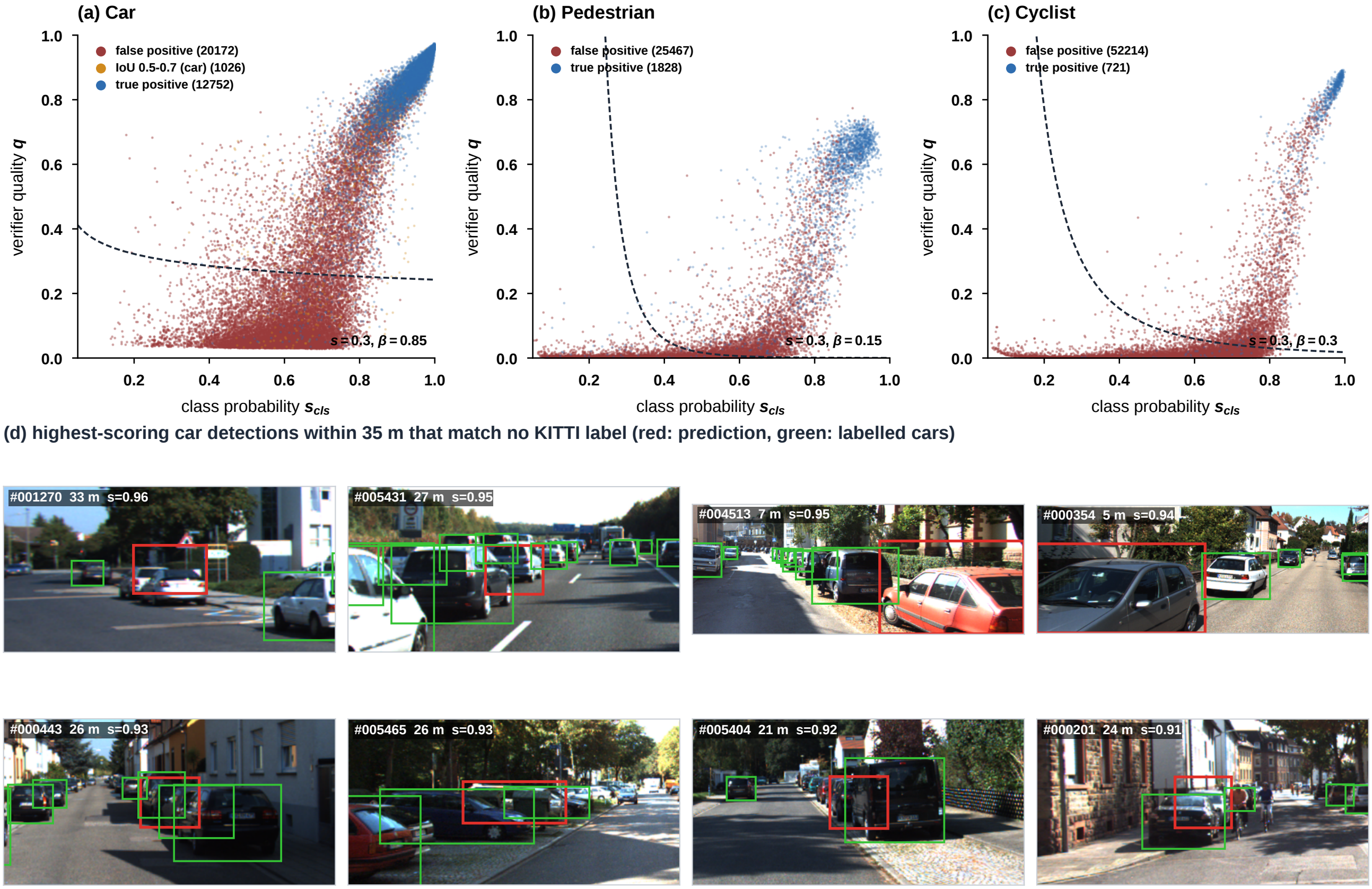

Figure S5. (a–c) Class probability $s_{cls}$ and verifier quality $q$ at the heatmap peak of every candidate with fused score $\geq 0.05$ on KITTI val (final model, single pass). True positive: IoU $\geq 0.7$ for cars, $\geq 0.5$ for pedestrians and cyclists; false positive: no overlap with any labelled object. The dashed curve is the detection threshold $s = 0.3$ of the fused score $s = s_{cls}^{1-\beta} q^{\beta}$. (d) Camera crops of the highest-scoring car detections within 35 m that match no KITTI label (red: projected prediction; green: labelled cars and vans).